\documentclass[letterpaper]{article}
    \usepackage[ccby]{aaai2027}
    \usepackage[hyphens]{url}
    \usepackage{amsmath}
    \usepackage{graphicx}
    \usepackage{booktabs}
    \usepackage{multirow}
    \usepackage{natbib}
    \usepackage{caption}
    \title{IAU-Bench: A New Benchmark Towards Fine-Grained Industrial Anomaly Understanding with Multimodal Large Language Models}

    \author{
        Dongqing Liu\textsuperscript{\rm 1,2,3},
        Mengshi Qi\textsuperscript{\rm 1,2,3}\footnote{Corresponding author (qms@bupt.edu.cn).}
    }
    \affiliations{
        \textsuperscript{\rm 1}State Key Laboratory of Networking and Switching Technology\\
        \textsuperscript{\rm 2}Beijing Key Laboratory of Internet of Things and Intelligent Computing\\
        \textsuperscript{\rm 3}Beijing University of Posts and Telecommunications, Beijing, China
    }

\begin{document}

    \maketitle

    \begin{abstract}
    As industrial inspection moves toward flexible quality control, detecting abnormality alone is often insufficient. A useful inspection model should understand what is abnormal, where the evidence appears, and how the defect affects the inspected object, so that anomaly decisions are grounded in object-specific visual evidence. Existing industrial anomaly resources mainly support recognition/localization protocols or evaluation-only question answering, leaving understanding-oriented supervision and automatic evaluation misaligned. To bridge this gap, we introduce \textbf{IAU-Bench}, a new training-and-evaluation dataset for \textbf{I}ndustrial \textbf{A}nomaly \textbf{U}nderstanding. In this dataset, each example pairs a normal reference with a query image and asks a multiple-choice question about anomaly evidence, object context, or defect implications. In total, IAU-Bench contains 91,308 questions over 111 object categories and 362 defect categories, with answer labels and four-stage inspection traces. Based on IAU-Bench, we post-train Qwen3-VL-8B-Instruct into \textbf{Anomaly-IAU-8B} with supervised fine-tuning and rule-based Group Relative Policy Optimization (GRPO). Anomaly-IAU reaches 90.2/67.2 accuracy/BERTScore-F1 on IAU-Bench and 84.20 average accuracy on MMAD, with gains concentrated on defect analysis, description, localization, and object-level reasoning. These results show that anomaly understanding supervision helps models move from defect detection to evidence-grounded industrial judgment and remains effective on an external benchmark.
\end{abstract}

    \begin{links}
    \link{Code and Dataset}{https://github.com/MICLAB-BUPT/IAU_Bench}
    \end{links}

    \section{Introduction}
    Industrial anomaly detection (IAD) is a central problem in visual inspection. Deployed systems need to identify subtle deviations from normal products while generalizing across object categories, defect appearances, viewpoints, and manufacturing environments. In practice, this also requires separating harmless appearance variation from defects whose meaning depends on the inspected part and product function. Classical datasets and methods have made substantial progress on image-level anomaly classification, localization, and segmentation \citep{bergmann2019mvtec,zou2022visa,bergmann2022loco,roth2022patchcore,zavrtanik2021draem,wang2024realiad}. Recent vision-language approaches further strengthen zero-/few-shot anomaly detection through CLIP-style transfer, prompt learning, and anomaly-aware adaptation \citep{radford2021clip,jeong2023winclip,li2024musc,zhou2024anomalyclip,li2024promptad,ma2025aaclip}. These advances provide strong visual normality modeling. A practical inspection assistant should go beyond returning a score or mask. It should compare a query image with normal references, identify defect evidence, and explain the consequence of the defect for the inspected object, because the same visual mark can have different importance on different industrial components.

    \begin{figure}[t]
    \centering
    \includegraphics[width=\columnwidth]{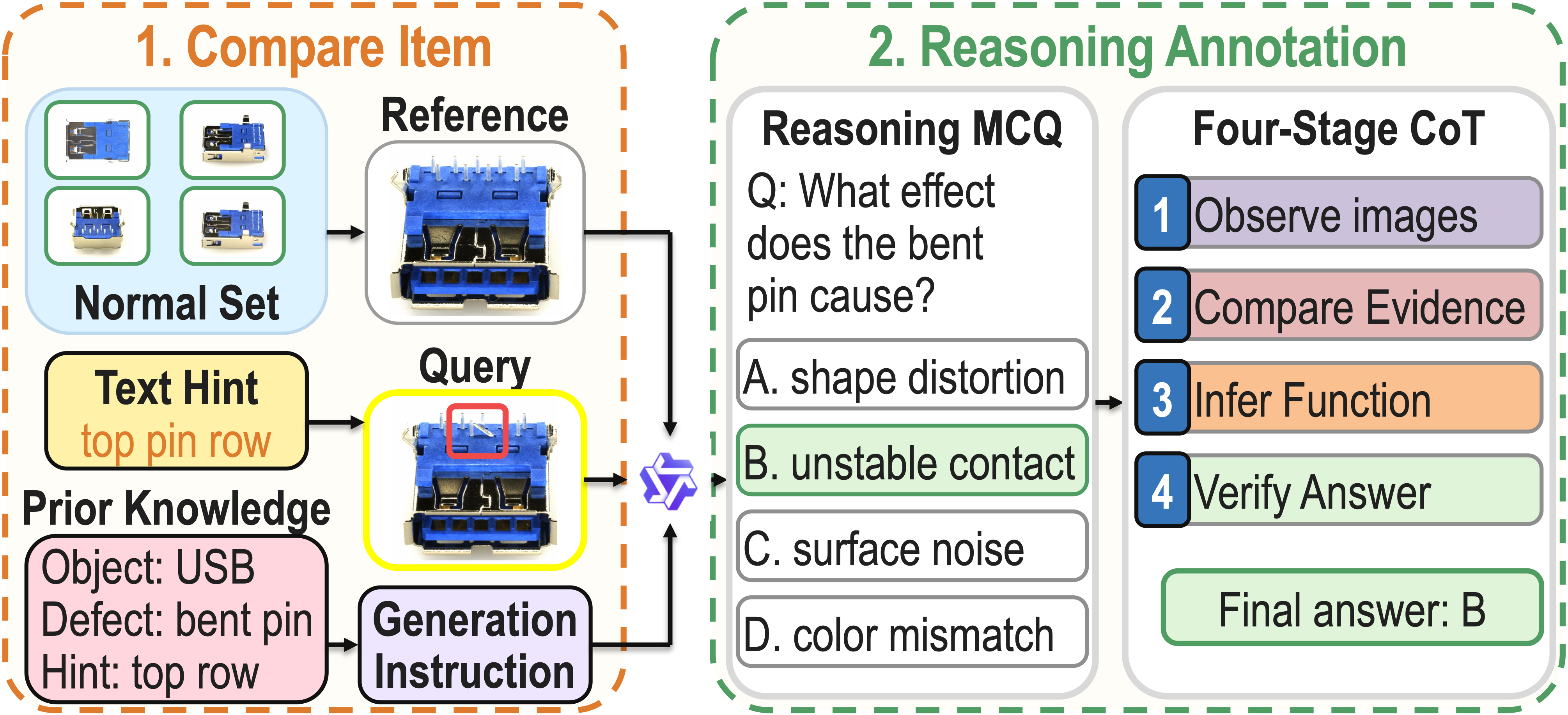}
    \caption{Construction of IAU-Bench. We use Qwen3.5-27B as the teacher generator to convert normal references, a query image, metadata, and generation instructions into a fixed-answer reasoning multiple-choice question (MCQ) and a four-stage inspection trace. Text hints and prior knowledge are teacher-only; evaluated models see only the image pair, question, and options.}
    \label{fig:data_pipeline}
    \end{figure}

    \begin{figure}[t]
    \centering
    \includegraphics[width=\columnwidth]{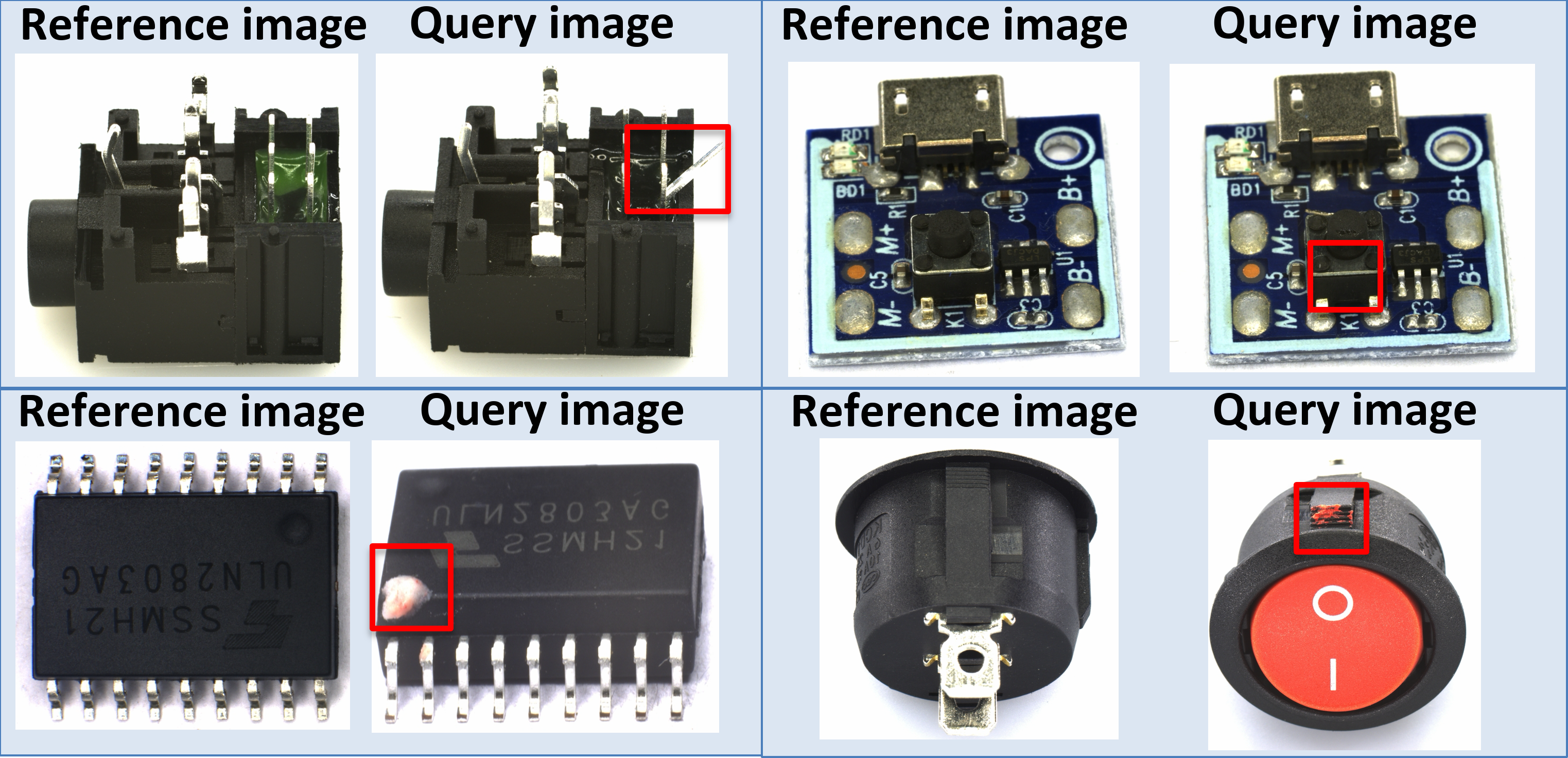}
    \caption{Representative IAU-Bench inspection pairs. Each example contains a normal reference image and a query image from industrial quality inspection; red boxes illustrate local visual evidence used to form anomaly-understanding questions and are not drawn on model inputs.}
    \label{fig:iau_bench_examples}
    \end{figure}

    Multimodal large language models (MLLMs) provide a natural interface for this broader setting because they combine visual perception, language reasoning, and question answering (QA) \citep{li2023blip2,liu2023llava}. Recent industrial MLLM studies move beyond anomaly scores toward visual instruction tuning, normal-reference comparison, and explainable defect analysis \citep{xu2025zeroshot,jiang2025mmad,zhang2025eiad,jiang2026adcopilot,kang2026judo}. This shift creates a sharper data requirement. Industrial anomaly understanding (IAU) needs paired visual comparison, defect semantics, and automatically scorable outputs in the same protocol. Unlike generic visual QA, the model must condition its answer on a normal reference, the visible difference in the query, and the role of the affected product part. As shown in Figure~\ref{fig:data_pipeline}, our data construction process turns normal references, query images, metadata, and generation instructions into fixed-answer reasoning multiple-choice questions (MCQs) with four-stage inspection traces. Without this combination, models can answer whether an image is abnormal while still missing the affected component, the supporting evidence, or the functional implication that makes the defect important.

    Existing MLLM-based anomaly methods cover complementary parts of this requirement. MMAD~\citep{jiang2025mmad} establishes a multiple-choice evaluation suite for industrial anomaly detection; Anomaly-Instruct-125K~\citep{xu2025zeroshot} provides instruction data for anomaly detection and reasoning; MMR-AD~\citep{yao2026mmrad} studies large-scale multimodal post-training for general anomaly detection; and MAU-GPT~\citep{wang2026maugpt} explores multi-type anomaly understanding. These methods show that industrial anomaly QA is moving beyond detection, but they still leave training and evaluation only partially aligned. Some emphasize evaluation without reusable training supervision, while others emphasize instruction tuning or model adaptation without the same paired-image answer contract. A unified framework should preserve normal-reference and query comparison, fixed MCQ answers, reasoning supervision, defect-effect questions, and external benchmark evaluation under one consistent protocol.

    To address this gap, we introduce \textbf{IAU-Bench}, a new benchmark for fine-grained Industrial Anomaly Understanding with MLLMs. As shown in Figure~\ref{fig:iau_bench_examples}, IAU-Bench treats inspection as reference-guided visual comparison rather than isolated image classification. Each query image is paired with a normal reference, and the visible defect evidence is tied to object context. For each sampled query, we attach a matched normal reference, preserve object and defect metadata, and generate a task-specific MCQ with fixed options, a ground-truth answer, and a four-stage inspection trace. The benchmark covers nine task types spanning anomaly decisions, defect type, defect appearance, defect location, defect effect, object category, object structure, object details, and product-level analysis. The anomaly-side tasks ask whether the model can identify, name, locate, describe, and analyze abnormal evidence. The object-side tasks ask whether the model understands the inspected product, its visible parts, and the object context needed to judge why a defect matters. The four-stage inspection trace records reference/query understanding, cross-image evidence localization, task-specific judgment, and final option verification, making the expected reasoning path explicit.

    Our main contributions can be summarized as follows:
    \begin{itemize}
        \item We introduce IAU-Bench, a new training-and-evaluation benchmark for fine-grained industrial anomaly understanding. It converts eight public unimodal anomaly datasets into 91,308 paired normal-reference/query reasoning MCQs from 28,688 industrial images, covering 111 object categories, 362 defect categories, and nine task types; each MCQ has a ground-truth answer and a four-stage inspection trace, totaling 37.2M text tokens.
        \item We benchmark representative MLLMs under one IAU protocol. The results quantify gaps in defect-effect understanding, object-side reasoning, and explanation alignment that image-level anomaly decisions do not capture.
        \item We develop a new baseline, Anomaly-IAU-8B, with supervised cold-start tuning and rule-based reinforcement learning (RL). Ablations and MMAD evaluation show that both stages improve IAU-Bench task performance, yielding 90.2/67.2 accuracy/BERTScore-F1 on IAU-Bench and 84.20 average accuracy on MMAD.
    \end{itemize}

    \begin{figure*}[!t]
    \centering
    \includegraphics[width=0.9\textwidth]{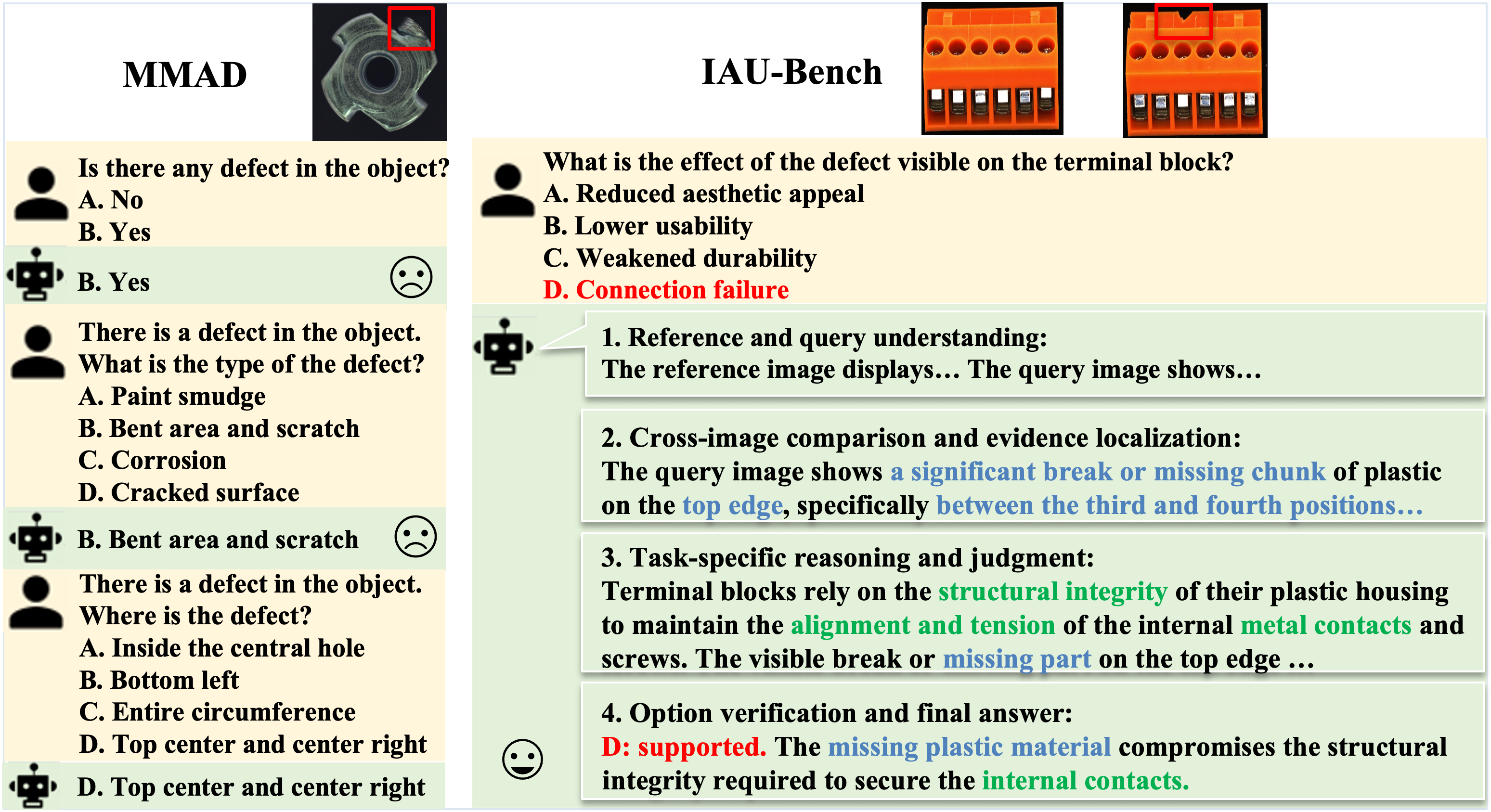}
    \caption{Comparison between MMAD-style anomaly QA and IAU-Bench. MMAD uses compact defect questions with final answers, whereas IAU-Bench pairs a normal reference and query image with a task-specific MCQ and a four-stage inspection trace. Blue text marks localized visual evidence, green text marks object-function reasoning, and red text marks the final supported option. D is unique: the missing housing impairs contact alignment, making connection failure the most immediate risk.}
    \label{fig:iau_examples_vs_mmad}
    \end{figure*}

    \section{Related Work}

    \textbf{Industrial Anomaly Detection.}~Industrial anomaly detection has been widely studied as a visual recognition problem. MVTec AD~\citep{bergmann2019mvtec}, VisA~\citep{zou2022visa}, MVTec LOCO AD~\citep{bergmann2022loco}, and Real-IAD~\citep{wang2024realiad} define normal-versus-abnormal industrial imagery at different scales, including surface defects, logical anomalies, and multi-view inspection settings. Conventional methods model normality through retrieval, distribution estimation, student-teacher matching, flow modeling, and distillation~\citep{roth2022patchcore,defard2021padim,wang2021stfpm,gudovskiy2022cflow,deng2022reverse}. Other lines study unified multi-class modeling and reconstruction-based learning for localization-oriented anomaly detection~\citep{you2022unified,zavrtanik2021draem}. More recent vision-language approaches adapt CLIP-style representations for zero-/few-shot anomaly classification, segmentation, or localization~\citep{jeong2023winclip,li2024musc,zhou2024anomalyclip,li2024promptad}. Prompt- and context-adaptation variants further improve anomaly-aware transfer across industrial categories~\citep{cao2024adaclip,qu2024vcpclip,ma2025aaclip}. Video anomaly detection~\citep{wang2026vto} and structured visual understanding~\citep{lv2024sgformer,lv2025robosgg,qi2026dcsam,qi2026trajectory,qi2026balancedpose} also link visual evidence to object-level semantics. IAU-Bench builds on these methods but changes the output interface from scores or masks to reasoning MCQs over normal-reference/query image pairs, where the answer must be tied to the inspected object and the visible evidence.

    \noindent\textbf{Industrial Anomaly QA.}~MLLMs create a new data setting for industrial inspection because models such as BLIP-2 and LLaVA connect visual encoders with language models for image-conditioned question answering and instruction following \citep{li2023blip2,liu2023llava}. Evidence chains, chain-of-thought explanations, and counterfactual learning further strengthen multimodal reasoning~\citep{qi2026chainofevidence,qi2026actionform,qi2026counterfactual}. MMAD~\citep{jiang2025mmad} defines a comprehensive multiple-choice benchmark for MLLMs in industrial anomaly detection. Anomaly-Instruct-125K and VisA-D\&R~\citep{xu2025zeroshot} connect anomaly detection to visual instruction tuning and reasoning evaluation. MMR-AD~\citep{yao2026mmrad} provides large-scale multimodal post-training data for general anomaly detection, and MAU-GPT~\citep{wang2026maugpt} introduces MAU-Set for multi-type anomaly understanding. IAU-Bench is complementary to these resources. It aligns paired visual comparison, final-answer supervision, reasoning supervision, and defect-effect questions over the same examples, so training and evaluation share the same answer space. This alignment reduces the mismatch between free-form post-training targets and separate benchmark labels.

    \noindent\textbf{Industrial MLLM Post-Training.}~Several systems adapt MLLMs to industrial inspection. AnomalyGPT, EIAD, AD-Copilot, and JUDO explore instruction tuning, explainable QA, normal-reference comparison, and domain reasoning~\citep{gu2024anomalygpt,zhang2025eiad,jiang2026adcopilot,kang2026judo}. More recent systems based on Group Relative Policy Optimization (GRPO), including AnomalyR1, IAD-R1, AD-FM, OmniAD, and EMIT, optimize industrial anomaly responses with explicit reasoning or difficulty-aware signals~\citep{chao2025anomalyr1,li2025iadr1,liao2025adfm,zhao2025omniad,guan2025emit}. Reinforcement learning, tree search, and efficient parallelism also advance vision-language model reasoning and training~\citep{deng2026pigeon,deng2025globallocal,qi2025synergistic}. Complementary to these model-centric works, IAU-Bench provides a shared resource layer for comparing such strategies under one protocol, where the same examples preserve task labels, answer options, references, query images, and traces.

    \section{IAU-Bench Benchmark}

    \subsection{Dataset Design}

    IAU-Bench is built from eight public industrial sources, including Real-IAD~\citep{wang2024realiad}, PD-REAL~\citep{qin2023pdreal}, Manta~\citep{fan2025manta}, MIAD~\citep{bao2023miad}, CableInspect~\citep{arodi2024cableinspect}, IMDD-1M~\citep{ni2026imdd1m}, BSData~\citep{schlagenhauf2021bsdata}, and 3CAD~\citep{yang2025threedcad}. These sources cover multi-view products, tiny components, maintenance scenes, cable inspection, surface defects, and consumer-electronics objects, as summarized in Table~\ref{tab:dataset_composition}. Each IAU-Bench item contains a normal-reference image, a query image, an inspection question, two or four candidate answers, and a ground-truth option. The same clean item is exported into aligned direct-answer and trace-to-answer views.

    \begin{table}[t]
    \centering
    \small
    \setlength\tabcolsep{0pt}
    \begin{tabular*}{\columnwidth}{@{\extracolsep{\fill}}lrrrr@{}}
    \toprule
    Source & Img. & Ques. & Obj. & Def. \\
    \midrule
    Real-IAD & 20,831 & 75,107 & 30 & 9 \\
    PD-REAL & 679 & 4,516 & 15 & 11 \\
    Manta & 3,010 & 4,095 & 38 & 42 \\
    MIAD & 1,487 & 1,878 & 6 & 9 \\
    CableInspect & 1,288 & 1,727 & 3 & 7 \\
    IMDD-1M & 784 & 2,335 & 10 & 258 \\
    BSData & 406 & 933 & 1 & 1 \\
    3CAD & 203 & 717 & 8 & 25 \\
    \midrule
    SUM & 28,688 & 91,308 & 111 & 362 \\
    \bottomrule
    \end{tabular*}
    \caption{Source statistics for IAU-Bench. Img., Ques., Obj., and Def. denote sampled images, generated questions, object categories, and defect categories, respectively.}
    \label{tab:dataset_composition}
    \end{table}

    \begin{table}[!t]
    \centering
    \begingroup
    \small
    \setlength{\tabcolsep}{1.5pt}
    \begin{tabular*}{\columnwidth}{@{\extracolsep{\fill}}lcccc@{}}
    \toprule
    \textbf{Dataset} &
    \shortstack[c]{\textbf{Obj.}/\\\textbf{Def.}} &
    \shortstack[c]{\textbf{Img.}/\\\textbf{Ques.}} &
    \shortstack[c]{\textbf{Tok.}/\\\textbf{Samp.}} &
    \shortstack[c]{\textbf{Output}/\\\textbf{Trace}} \\
    \midrule
    MMAD & 38/244 & 8.4/39.7 & 0.58/14.6 & MCQ/No \\
    Anom.-Inst. & 463/-- & 125.0/125.0 & 10.0/80 & Open/Short \\
    MMR-AD & 188/395 & 127.1/127.1 & 26.0/204.5 & Det.-Loc./Detail \\
    \midrule
    IAU-Bench & 111/362 & 28.7/91.3 & 37.2/407.8 & MCQ/Detail \\
    \bottomrule
    \end{tabular*}
    \endgroup
    \caption{Comparison with existing multimodal industrial anomaly QA resources. Obj./Def. reports object and defect categories; Img./Ques. reports image and question counts in thousands; Tok./Samp. reports text tokens in millions and tokens per question; Anom.-Inst. denotes Anomaly-Instruct-125K and Det.-Loc. denotes detection and localization outputs. IAU-Bench provides reasoning MCQs, detailed traces, and the largest text-token supervision among the listed resources.}
    \label{tab:dataset_comparison}
    \end{table}

    \subsection{Data Construction}

    As shown in Figure~\ref{fig:data_pipeline}, IAU-Bench converts cleaned industrial image sources into paired-image reasoning questions. For each query image, we select a valid normal reference (queries without one are discarded), attach object and defect metadata, and use Qwen3.5-27B as the teacher generator for questions, options, answers, and traces. Each teacher prompt fixes the role, inputs, task instruction, option constraints, and output format, and the generated items are quality-filtered and divided into query-disjoint splits.

    Generated candidates are validated before export so that visual roles, task labels, answer options, and traces remain compatible with the paired-image inspection contract. Rows linked to official MMAD images or copied MMAD items are excluded from IAU-Bench, preserving MMAD as an external evaluation benchmark.

    \subsection{Question Design for IAU}

    IAU-Bench defines nine task types that go beyond a normal/abnormal decision. Five tasks focus on anomaly evidence, including Anomaly Discrimination (AD), Defect Classification (DC), Defect Description (DD), Defect Localization (DL), and Defect Analysis (DA). AD is a binary normal/abnormal question with two options, while the other eight tasks use four options. These tasks ask the model to move from presence detection to defect naming, visual description, spatial evidence, and product consequence. DA focuses on how a visible defect affects the inspected product, such as connection failure, weakened durability, assembly mismatch, reduced usability, or degraded appearance.

    The remaining four tasks provide object-side grounding through Object Category (OC), Object Detail (OD), Object Structure (OS), and Object Analysis (OA). They test product identity, visible parts, markings, pins, holes, contact points, and structural layout, which determine whether a defect is cosmetic or functionally disruptive. The taxonomy therefore couples two abilities that are often separated in anomaly benchmarks. The model must see the abnormal region and understand why that region matters for a specific product. Following MMAD's seven groups, results report OC as Object Classification and pool OA, OD, and OS into Object Analysis.

    As shown in Figure~\ref{fig:iau_examples_vs_mmad}, IAU-Bench presents each defect question as a reference-query inspection case. Unlike compact MMAD-style prompts, each IAU item asks the model to choose a fixed MCQ answer and support it with a trace, moving from image comparison and evidence localization to task judgment and option verification.

    \subsection{Statistics and Protocol}

    Compared with MMAD, Anomaly-Instruct-125K, and MMR-AD, IAU-Bench keeps the paired-image interface used by industrial anomaly QA resources while adding aligned answer and reasoning views, reasoning MCQs, and a dedicated defect-effect question family (see Table~\ref{tab:dataset_comparison}). IAU-Bench contains 91,308 reasoning MCQs from 28,688 sampled industrial images and 37.2M target tokens, covering 111 object categories and 362 defect categories across anomaly-side and object-side task families. Evaluation uses one paired-image protocol. A model receives the normal reference, query image, question, and its options, then produces a parseable final answer. Multiple-choice accuracy is the primary metric; trace-generating models are also evaluated with BERTScore-F1 between the generated and reference traces, averaged over the four stages. Because the splits are query-disjoint, no test query image is seen during training.

    \section{Proposed Baseline: Anomaly-IAU}

    \subsection{Overview}

    Based on IAU-Bench, we build \textbf{Anomaly-IAU}, an industrial anomaly understanding model post-trained from Qwen3-VL-8B-Instruct. The pipeline uses trace-to-answer supervised fine-tuning (SFT) followed by rule-based GRPO. SFT aligns the model with paired reference/query inspection and gives GRPO a stable cold start; GRPO then optimizes the same answer contract with deterministic rewards rather than a learned judge.

    \subsection{Trace-to-Answer IAU Response}

    For an input \(x=(I_r,I_q,u,\mathcal{A})\), where \(I_r\) is the normal reference image, \(I_q\) is the query image, \(u\) is the IAU question, and \(\mathcal{A}\) is the set of candidate options, the model outputs a response \(o\). We require \(o\) to provide an evidence-grounded trace and end with a parseable final-answer line. This trace-to-answer format trains the model to justify the decision through four ordered stages covering reference/query understanding, cross-image comparison and evidence localization, task-specific judgment, and option verification. The stage order makes the model state the visual evidence before verifying the answer choice, which matches the comparison process required by IAU tasks. The final option remains easy to parse for automatic scoring. The same prompt and parser are used in training and evaluation.

    \subsection{Cold-Start Supervised Fine-Tuning}

    General MLLMs are not initially aligned with industrial anomaly questions, where the functional meaning of small visual differences depends on object context. Directly applying RL to this setting gives noisy feedback because early responses often miss the final-option line or the ordered trace. We therefore first train on the trace-to-answer IAU view. Given the set \(\mathcal{D}_{\mathrm{sft}}\) of supervised pairs \((x,o^\ast)\), the SFT objective is formulated as follows:
    \begin{equation}
    \begin{aligned}
    \mathcal{L}_{\mathrm{sft}}(\theta)&=-\frac{1}{|\mathcal{D}_{\mathrm{sft}}|}\sum_{(x,o^\ast)\in\mathcal{D}_{\mathrm{sft}}}\ell_\theta(x,o^\ast),\\
    \ell_\theta(x,o^\ast)&=\frac{1}{T}\sum_{t=1}^{T}\log\pi_\theta(o^\ast_t\,|\,x,o^\ast_{<t}).
    \end{aligned}
    \label{eq:iau_sft}
    \end{equation}
    Here \(o^\ast\) is the teacher trace-to-answer response with \(T=|o^\ast|\) tokens, \(o^\ast_t\) is its \(t\)-th token and \(o^\ast_{<t}\) denotes the tokens before it, \(\ell_\theta\) is its mean token log-likelihood, and \(\pi_\theta\) is the autoregressive policy with trainable parameters \(\theta\). This stage teaches the base model to compare the two images, recognize the nine IAU task types, produce a valid final option, and associate defect evidence with component function. The resulting policy is used as both the GRPO initialization and the Kullback--Leibler (KL) reference.

    \begin{table*}[t]
    \centering
    \small
    \setlength\tabcolsep{2.0pt}
    \begin{tabular*}{\textwidth}{@{\extracolsep{\fill}}lccccccccc@{}}
    \toprule\toprule
                            &                         & Anomaly        & \multicolumn{4}{c}{Defect}                             & \multicolumn{2}{c}{Object} &                           \\
    \cmidrule(lr){3-3}\cmidrule(lr){4-7}\cmidrule(lr){8-9}
    \multirow{-2}{*}{Model} & \multirow{-2}{*}{Scale} & Discrimination & Classification & Localization & Description & Analysis & Classification & Analysis & \multirow{-2}{*}{Average} \\
    \midrule
    Qwen2.5-VL & 7B & 67.6/29.1 & 45.1/25.5 & 60.0/29.3 & 54.0/26.5 & 43.2/24.2 & 79.6/24.6 & 88.2/31.0 & 64.6/27.9 \\
    Qwen3-VL & 8B & 76.3/29.7 & 54.7/28.9 & 72.6/31.3 & 66.3/29.7 & 47.2/27.0 & 76.6/28.2 & 87.8/29.5 & 70.9/29.3 \\
    InternVL3 & 8B & 70.0/28.2 & 46.6/25.5 & 56.4/27.8 & 52.5/25.7 & 50.9/23.6 & 69.4/24.0 & 87.4/27.9 & 64.7/26.6 \\
    InternVL3.5 & 8B & 65.5/26.8 & 38.0/24.2 & 57.5/25.3 & 56.8/24.8 & 46.5/22.0 & 58.7/23.4 & 87.3/28.2 & 61.1/25.5 \\
    LLaVA-Llama3 & 8B & 53.0/22.5 & 34.5/20.3 & 34.8/26.3 & 38.3/20.5 & 55.8/19.7 & 53.4/17.2 & 76.7/25.5 & 52.2/22.4 \\
    \midrule
    Anomaly-IAU & 8B & \textbf{83.3}/\textbf{66.0} & \textbf{95.4}/\textbf{68.7} & \textbf{78.7}/\textbf{68.4} & \textbf{96.1}/\textbf{69.4} & \textbf{88.6}/\textbf{63.4} & \textbf{99.0}/\textbf{66.9} & \textbf{95.5}/\textbf{67.8} & \textbf{90.2}/\textbf{67.2} \\
    \bottomrule\bottomrule
    \end{tabular*}
    \caption{IAU-Bench test results under the paired-image protocol. Each entry reports accuracy/BERTScore-F1; best results are \textbf{bold}. All nine tasks are covered: Object Analysis pools OA, OD, and OS, and Average is accuracy over all test questions. Anomaly-IAU achieves the top result in each task group, with especially large gains on defect-understanding tasks.}
    \label{tab:iau_main_results}
    \end{table*}

    \begin{table*}[t]
    \centering
    \small
    \setlength\tabcolsep{2.0pt}
    \begin{tabular*}{\textwidth}{@{\extracolsep{\fill}}lccccccccc@{}}
    \toprule\toprule
                            &                         & Anomaly        & \multicolumn{4}{c}{Defect}                             & \multicolumn{2}{c}{Object} &                           \\
    \cmidrule(lr){3-3}\cmidrule(lr){4-7}\cmidrule(lr){8-9}
    \multirow{-2}{*}{Model} & \multirow{-2}{*}{Scale} & Discrimination & Classification & Localization & Description & Analysis & Classification & Analysis & \multirow{-2}{*}{Average} \\
    \midrule
    Human (expert) & -- & 95.24 & 75.00 & 92.31 & 83.33 & 94.20 & 86.11 & 80.37 & 86.65 \\
    Human (ordinary) & -- & 86.90 & 66.25 & 85.58 & 71.25 & 81.52 & 89.58 & 69.72 & 78.69 \\
    \midrule
    Gemini-1.5-Pro & -- & 68.63 & 60.12 & 58.56 & 70.38 & 82.46 & 89.20 & 82.25 & 73.09 \\
    GPT-4o & -- & 68.63 & 65.80 & 55.62 & 73.21 & 83.41 & 94.98 & 82.80 & 74.92 \\
    Seed1.5-VL & -- & 65.30 & 64.32 & 63.35 & 73.80 & 84.38 & 91.65 & 83.67 & 75.21 \\
    Seed1.5-VL$^\dagger$ & -- & 55.86 & 62.36 & 63.03 & 72.36 & 83.69 & 94.46 & 84.83 & 73.80 \\
    \midrule
    InternVL2 & 8B & 59.97 & 43.85 & 47.91 & 57.60 & 78.10 & 74.18 & 80.37 & 63.14 \\
    InternVL2 & 76B & 68.25 & 54.22 & 56.66 & 66.30 & 80.47 & 86.40 & 82.92 & 70.75 \\
    Qwen2.5-VL & 7B & 71.10 & 56.02 & 60.69 & 64.13 & 78.26 & 91.49 & 83.67 & 72.19 \\
    Qwen2.5-VL & 72B & 72.66 & 62.31 & 67.16 & 73.56 & 81.95 & 94.30 & 86.78 & 76.96 \\
    InternVL3.5 & 8B & 64.93 & 48.33 & 53.83 & 58.65 & 78.00 & 71.97 & 81.24 & 65.28 \\
    Qwen3-VL & 8B & 68.71 & 63.27 & 61.01 & 68.18 & 79.99 & 92.27 & 83.96 & 73.91 \\
    Qwen3-VL$^\dagger$ & 8B & 56.29 & 62.17 & 60.93 & 75.34 & 84.58 & 93.59 & 84.26 & 73.88 \\
    \midrule
    AnomalyGPT (2024, AAAI) & 7B & 65.57 & 27.49 & 27.97 & 36.86 & 32.11 & 29.84 & 35.82 & 36.52 \\
    EIAD (2025, ICME) & 8B & 60.50 & 50.70 & 55.60 & 67.80 & 76.90 & 91.80 & 82.70 & 69.40 \\
    AnomalyR1$^{\dagger\ast}$ (2025) & 3B & 60.62 & 63.56 & 70.14 & 80.47 & 85.28 & 92.48 & 86.15 & 76.96 \\
    OmniAD$^{\dagger\ast}$ (2025) & 7B & 68.80 & 78.80 & 75.50 & 67.20 & 86.40 & \textbf{96.00} & 86.40 & 79.90 \\
    EMIT$^{\dagger\ast}$ (2025) & 8B & 73.87 & \textbf{80.85} & 76.39 & 83.00 & 85.92 & 90.26 & 83.37 & 81.95 \\
    AD-Copilot$^\dagger$ (2026) & 7B & 73.95 & 74.29 & 76.40 & 84.92 & 86.93 & 91.86 & 87.67 & 82.29 \\
    \midrule
    Anomaly-IAU & 8B & \textbf{79.54} & 74.03 & \textbf{76.66} & \textbf{86.02} & \textbf{88.74} & 95.09 & \textbf{89.35} & \textbf{84.20} \\
    \bottomrule\bottomrule
    \end{tabular*}
    \caption{MMAD 1-shot results under the standard grouped protocol. We report grouped accuracies and the overall average; best model results are \textbf{bold}. $^\dagger$ denotes explicit thinking/reasoning and $^\ast$ denotes anomaly-domain data or knowledge.}
    \label{tab:mmad_results}
    \end{table*}

    \subsection{GRPO Optimization}

    After SFT, we further optimize Anomaly-IAU with rule-based GRPO. For each query \(x\), the rollout policy samples a group of \(G\) responses \(\{o_i\}_{i=1}^{G}\). Each response receives a scalar reward \(R_i=R(o_i,x)\), and responses are compared within the same group rather than against a learned critic. We maximize the clipped objective as follows:
    \begin{equation}
    \begin{aligned}
    \mathcal{J}_{\mathrm{grpo}}(\theta)&=\mathrm{E}_{x,\{o_i\}}\Big[\frac{1}{G}\sum_{i=1}^{G}\frac{1}{|o_i|}\sum_{t=1}^{|o_i|}m_{i,t}\\
    &\mathrel{\phantom{=}}-\beta\,D_{\mathrm{KL}}\big(\pi_\theta\,\|\,\pi_{\mathrm{ref}}\big)\Big],
    \end{aligned}
    \label{eq:iau_grpo_objective}
    \end{equation}
    where the expectation is over training queries and their sampled groups, \(|o_i|\) is the token length of \(o_i\), \(\beta\) is the KL coefficient, \(\pi_{\mathrm{ref}}\) is the frozen SFT reference policy, and \(m_{i,t}\) is the clipped surrogate term for the \(t\)-th token of \(o_i\) as follows:
    \begin{equation}
    m_{i,t}=\min\big\{\rho_{i,t}\hat{A}_i,\ \mathrm{clip}(\rho_{i,t},1-\epsilon,1+\epsilon)\,\hat{A}_i\big\},
    \label{eq:iau_grpo_clip}
    \end{equation}
    where \(\mathrm{clip}(\cdot)\) keeps the ratio within \mbox{\([1-\epsilon,1+\epsilon]\)} and \(\epsilon\) is the clipping radius. The token-level importance ratio compares the current policy with the rollout policy \(\pi_{\theta_{\mathrm{old}}}\) on token \(o_{i,t}\) given the preceding tokens \(o_{i,<t}\):
    \begin{equation}
    \rho_{i,t}(\theta)=\frac{\pi_\theta(o_{i,t}\,|\,x,o_{i,<t})}{\pi_{\theta_{\mathrm{old}}}(o_{i,t}\,|\,x,o_{i,<t})}.
    \label{eq:iau_grpo_ratio}
    \end{equation}
    The advantage normalizes rewards within the group:
    \begin{equation}
    \hat{A}_i=\frac{R_i-\mu_R}{\sigma_R+\delta},
    \label{eq:iau_grpo_advantage}
    \end{equation}
    where \(\mu_R\) and \(\sigma_R\) are the reward mean and standard deviation inside the group, and \(\delta\) is a small numerical constant. A response with reward above the group mean receives a positive advantage, while KL regularization and clipping keep the update close to the SFT-aligned behavior.

    \subsection{IAU Reward Design}

    The reward is designed around the IAU response contract rather than a single localization score. It combines a dominant task reward, lightweight structural rewards, answer-text consistency, and quality penalties. With \(y\) the ground-truth option and \(\hat{y}=\hat{y}(o)\) the option parsed from \(o\), the reward is
    \begin{equation}
    \begin{aligned}
    R(o,x)&=R_{\mathrm{task}}(y,\hat{y})+\lambda_{\mathrm{s}}R_{\mathrm{struct}}\\
    &\mathrel{\phantom{=}}+\lambda_{\mathrm{c}}R_{\mathrm{cons}}-\lambda_{\mathrm{q}}P_{\mathrm{qual}},
    \end{aligned}
    \label{eq:iau_reward}
    \end{equation}
    where \(\lambda_{\mathrm{s}},\lambda_{\mathrm{c}},\lambda_{\mathrm{q}}\ge0\) weight the three auxiliary terms. The task term provides the dominant signal:
    \begin{equation}
    R_{\mathrm{task}}(y,\hat{y})=
    \begin{cases}
    1, & \hat{y}=y,\\
    -1.25, & \hat{y}\ \text{is unparseable},\\
    -1, & \text{otherwise}.
    \end{cases}
    \label{eq:iau_task_reward}
    \end{equation}
    The other three terms are lightweight rule checks. \(\lambda_{\mathrm{s}}R_{\mathrm{struct}}\) adds 0.02 for a strictly formatted final-answer line and 0.04 for the four trace stages in order. \(R_{\mathrm{cons}}\) is given only when both the parsed option and its option text match the ground truth, with \(\lambda_{\mathrm{c}}=0.04\). \(\lambda_{\mathrm{q}}P_{\mathrm{qual}}\) penalizes malformed responses, deducting up to 0.05 for repeated lines, 0.20 for a duplicated final answer, and 0.25 for a missing or truncated one. These terms stay far smaller than the task reward, so the policy favors correct judgments with clean traces. No learned judge or semantic similarity score enters the online reward.

    GRPO also depends on reward variance within each response group, since all-correct, all-wrong, or all-unparseable groups provide little advantage signal. We therefore screen prompts with repeated SFT-policy samples and form a hard pool that favors mixed-outcome and recoverable prompts. In contrastive GRPO, one response slot uses the supervised trace as a positive anchor. This sampler changes only training; validation and test evaluation still use model-generated responses under the fixed benchmark protocol.

    \section{Experiments}

    \subsection{Experimental Setup}

    We evaluate three claims: whether representative MLLMs solve fine-grained paired-image IAU-Bench questions, whether trace SFT and rule-based RL improve accuracy and trace quality, and whether the learned comparison behavior transfers to MMAD after removing all MMAD-overlapping items from IAU-Bench. IAU-Bench baselines include Qwen2.5-VL-7B~\citep{qwen2025qwen25vl}, Qwen3-VL-8B~\citep{qwen2025qwen3vl}, InternVL3-8B~\citep{zhu2025internvl3}, InternVL3.5-8B~\citep{wang2025internvl35}, and LLaVA-Llama3-8B~\citep{liu2024llavanext,grattafiori2024llama3}. MMAD comparisons use grouped-protocol results from general MLLMs and anomaly-specialized systems \citep{jiang2025mmad,gu2024anomalygpt,zhang2025eiad,chao2025anomalyr1,zhao2025omniad,guan2025emit,jiang2026adcopilot}.

    \noindent\textbf{Metrics.}~All IAU-Bench evaluations use the same prompt, answer space, deterministic parser, and decoding protocol. Accuracy measures the final decision. For trace-generating models, BERTScore-F1 is macro-averaged over the four inspection stages.

    \noindent\textbf{Implementation details.} Anomaly-IAU adopts Qwen3-VL-8B-Instruct, applies low-rank adaptation (LoRA) with rank 16 and \(\alpha=16\) to language modules, freezes visual modules, and uses one parser for SFT validation, GRPO scoring, IAU-Bench evaluation, and MMAD transfer. All training uses four NVIDIA RTX 4090 GPUs. SFT uses learning rate \(2{\times}10^{-5}\), global batch size 4, and three epochs. GRPO uses 32 prompts per batch, \(G=8\) responses per prompt, \(\epsilon=0.2\), \(\beta=0.001\), and learning rate \(2{\times}10^{-6}\).

    \subsection{IAU-Bench Main Results}

\begin{figure}[t]
    \centering
    \includegraphics[width=\columnwidth]{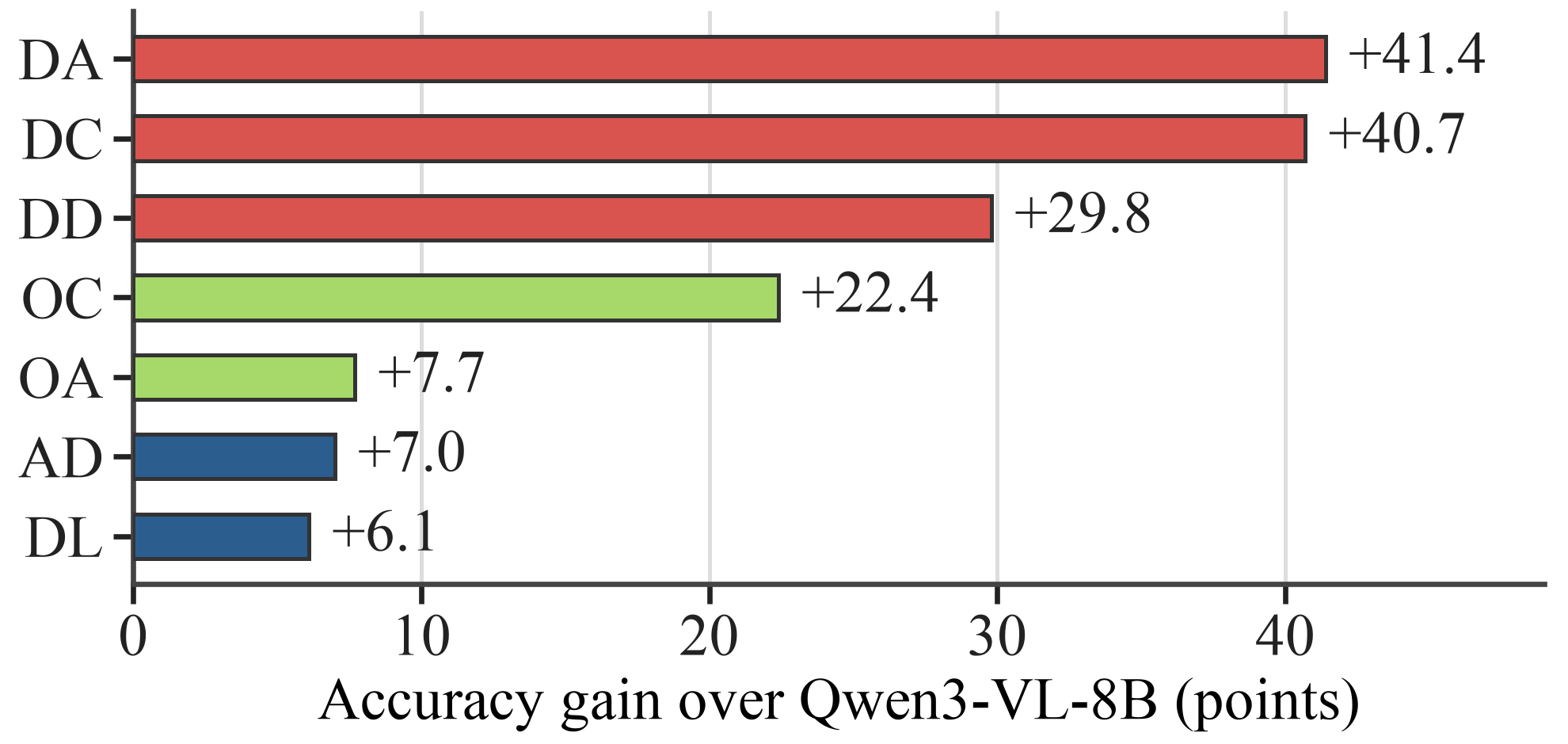}
    \caption{Task-wise IAU-Bench accuracy gains of Anomaly-IAU over Qwen3-VL-8B. Gains peak on defect-analysis, defect-classification, and defect-description tasks, where correct answers require interpreting visible evidence rather than only detecting abnormality.}
    \label{fig:taskwise_gain_qwen3vl8b}
    \end{figure}

    Under the paired-image IAU-Bench protocol, Anomaly-IAU reaches 90.2 accuracy and 67.2 BERTScore-F1, improving over Qwen3-VL-8B by 19.3 and 37.9 points (see Table~\ref{tab:iau_main_results}). The gain is not limited to binary anomaly detection. As shown in Figure~\ref{fig:taskwise_gain_qwen3vl8b}, the largest gains appear in semantic defect interpretation: Defect Analysis rises from 47.2 to 88.6, Defect Classification from 54.7 to 95.4, and Defect Description from 66.3 to 96.1. Object-side reasoning also improves, with 99.0 on Object Classification and 95.5 on Object Analysis, indicating that the model uses product context when judging why a visible change matters.

    \subsection{MMAD Benchmark Results}

    MMAD is used only for external transfer evaluation, not for IAU-Bench training. Anomaly-IAU obtains the highest listed model average, 84.20, numerically exceeding the reported AD-Copilot and EMIT results by 1.91 and 2.25 points (Table~\ref{tab:mmad_results}). The strongest transfer appears in evidence-to-meaning groups, including Anomaly Discrimination at 79.54, Defect Description at 86.02, Defect Analysis at 88.74, and Object Analysis at 89.35. Prior anomaly-specialized systems remain competitive on defect and object classification, so the gain mainly comes from analysis, description, and localization rather than category naming.

    \subsection{Post-Training Ablations}

    Relative to the full Anomaly-IAU model, removing the chain-of-thought (CoT) cold-start causes the largest drop, from 90.2 to 78.2 accuracy and from 67.2 to 42.1 BERTScore-F1 (Table~\ref{tab:iau_ablation}). Removing reasoning data still leaves answer labels but reduces trace quality by 21.9 points, showing that direct-answer supervision alone does not teach the intended inspection path. Removing rule-based RL lowers accuracy and BERTScore-F1 by 5.9 and 7.2 points. Removing contrastive sampling gives a smaller but consistent decline, so hard prompt groups sharpen the GRPO signal.

    \begin{table}[t]
    \centering
    \small
    \setlength\tabcolsep{3pt}
    \begin{tabular}{@{}lcc@{}}
    \toprule
    Setting & Acc. $\uparrow$ & \shortstack{BERTScore\\F1} $\uparrow$ \\
    \midrule
    w/o reasoning data & 82.4 & 45.3 \\
    w/o CoT Cold-Start & 78.2 & 42.1 \\
    w/o Reinforcement Learning & 84.3 & 60.0 \\
    w/o Contrastive Sampling & 86.0 & 63.5 \\
    \midrule
    Anomaly-IAU & \textbf{90.2} & \textbf{67.2} \\
    \bottomrule
    \end{tabular}
    \caption{Ablation study on IAU-Bench. Each row removes one training component from Anomaly-IAU; Acc.\ denotes accuracy, and best results are \textbf{bold}.}
    \label{tab:iau_ablation}
    \end{table}

    \begin{figure}[t]
    \centering
    \includegraphics[width=\columnwidth]{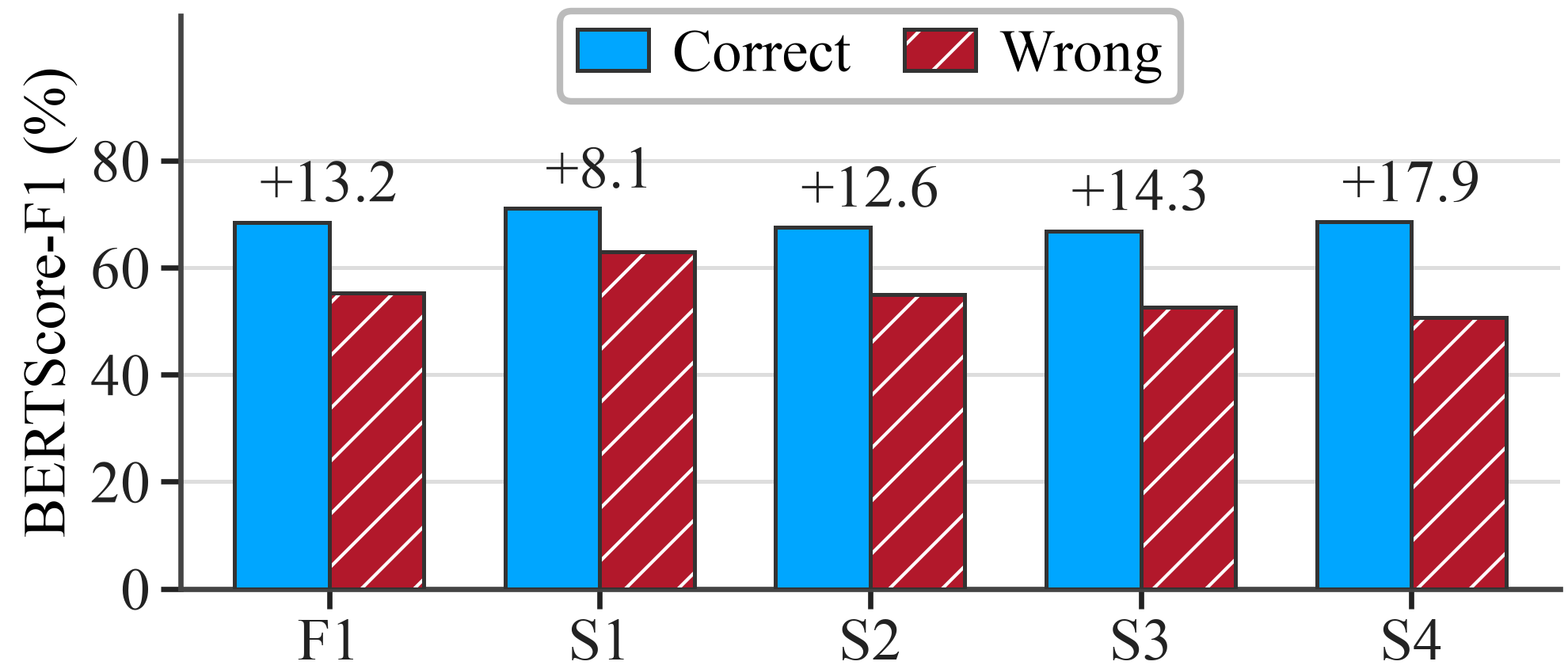}
    \caption{BERTScore-F1 split by final-answer correctness on IAU-Bench. Correct-answer responses have higher trace alignment than wrong-answer responses across the full trace and all four inspection stages.}
    \label{fig:correct_wrong_bertscore}
    \end{figure}

    \subsection{Diagnostic Analysis}

    Accuracy and trace alignment capture different parts of model behavior. Accuracy records whether the final option is correct, whereas BERTScore-F1 measures how closely the trace follows the intended comparison, localization, judgment, and option-verification stages. As shown in Figure~\ref{fig:correct_wrong_bertscore}, correct responses have higher trace alignment than wrong responses, 68.5 versus 55.3 on average. The gap appears in every stage and is largest in option verification, where correct answers score 68.5 versus 50.7. It is smallest in reference/query understanding and widens through evidence localization and task judgment. Many wrong responses still describe the two images, but fail when localized evidence must be tied to the correct option and product consequence. Accuracy alone cannot reveal where these failures occur, whereas the stage-wise scores can. 

    \section{Conclusion}

    In this paper, we presented IAU-Bench for industrial anomaly understanding, pairing normal-reference/query images with MCQ answers and four-stage inspection traces. The dataset turns inspection into questions about defect evidence, object context, and functional consequence, while keeping answers parseable for automatic evaluation. Built on this resource, Anomaly-IAU achieves strong results on both IAU-Bench and MMAD, especially on tasks that require evidence-grounded defect and object reasoning. These findings support reference-guided anomaly understanding as a practical path toward inspection models that reason from visible evidence to product-level consequences.

    \clearpage

    \section*{Acknowledgments}

    This work is partly supported by the National Natural Science Foundation of China under Grant 62572072 and the Bei{}jing Natural Science Foundation under Grant L243027.

    \bibliography{references}

\begin{thebibliography}{59}
\providecommand{\natexlab}[1]{#1}

\bibitem[{Arodi et~al.(2024)Arodi, Luck, Bedwani, Zaimi, Li, Pouliot, Beaudry, and Caron}]{arodi2024cableinspect}
Arodi, A.; Luck, M.; Bedwani, J.-L.; Zaimi, A.; Li, G.; Pouliot, N.; Beaudry, J.; and Caron, G.~M. 2024.
\newblock {CableInspect-AD}: An Expert-Annotated Anomaly Detection Dataset.
\newblock In \emph{NeurIPS}.

\bibitem[{Bao et~al.(2023)Bao, Chen, Li, Wang, Fei, Wu, Zhao, and Zheng}]{bao2023miad}
Bao, T.; Chen, J.; Li, W.; Wang, X.; Fei, J.; Wu, L.; Zhao, R.; and Zheng, Y. 2023.
\newblock {MIAD}: A Maintenance Inspection Dataset for Unsupervised Anomaly Detection.
\newblock In \emph{ICCV Workshops}, 993--1002.

\bibitem[{Bergmann et~al.(2022)Bergmann, Batzner, Fauser, Sattlegger, and Steger}]{bergmann2022loco}
Bergmann, P.; Batzner, K.; Fauser, M.; Sattlegger, D.; and Steger, C. 2022.
\newblock Beyond Dents and Scratches: Logical Constraints in Unsupervised Anomaly Detection and Localization.
\newblock \emph{IJCV}, 130: 947--969.

\bibitem[{Bergmann et~al.(2019)Bergmann, Fauser, Sattlegger, and Steger}]{bergmann2019mvtec}
Bergmann, P.; Fauser, M.; Sattlegger, D.; and Steger, C. 2019.
\newblock {MVTec AD}: A Comprehensive Real-World Dataset for Unsupervised Anomaly Detection.
\newblock In \emph{CVPR}, 9592--9600.

\bibitem[{Cao et~al.(2024)Cao, Xu, Sun, Cheng, Duan, Gao, and Shen}]{cao2024adaclip}
Cao, Y.; Xu, X.; Sun, C.; Cheng, Y.; Duan, Z.; Gao, L.; and Shen, W. 2024.
\newblock {AdaCLIP}: Adapting {CLIP} with Hybrid Learnable Prompts for Zero-Shot Anomaly Detection.
\newblock In \emph{ECCV}, 55--72.

\bibitem[{Chao et~al.(2025)Chao, Liu, Tang, and Wu}]{chao2025anomalyr1}
Chao, Y.; Liu, J.; Tang, J.; and Wu, G. 2025.
\newblock {AnomalyR1}: A {GRPO}-based End-to-End {MLLM} for Industrial Anomaly Detection.
\newblock arXiv:2504.11914.

\bibitem[{Defard et~al.(2021)Defard, Setkov, Loesch, and Audigier}]{defard2021padim}
Defard, T.; Setkov, A.; Loesch, A.; and Audigier, R. 2021.
\newblock {PaDiM}: A Patch Distribution Modeling Framework for Anomaly Detection and Localization.
\newblock In \emph{ICPR Workshops}, 475--489.

\bibitem[{Deng and Li(2022)}]{deng2022reverse}
Deng, H.; and Li, X. 2022.
\newblock Anomaly Detection via Reverse Distillation from One-Class Embedding.
\newblock In \emph{CVPR}, 9727--9736.

\bibitem[{Deng, Qi, and Ma(2025)}]{deng2025globallocal}
Deng, W.; Qi, M.; and Ma, H. 2025.
\newblock Global-Local Tree Search in {VLMs} for {3D} Indoor Scene Generation.
\newblock In \emph{CVPR}, 8975--8984.

\bibitem[{Deng, Zhang, and Qi(2026)}]{deng2026pigeon}
Deng, W.; Zhang, X.; and Qi, M. 2026.
\newblock Active Exploring like a Pigeon: Reinforcing Spatial Reasoning via Agentic Vision-Language Models.
\newblock In \emph{ICML}.

\bibitem[{Fan et~al.(2025)Fan, Fan, Hu, Ding, Di, Yi, Pagnucco, and Song}]{fan2025manta}
Fan, L.; Fan, D.; Hu, Z.; Ding, Y.; Di, D.; Yi, K.; Pagnucco, M.; and Song, Y. 2025.
\newblock {MANTA}: A Large-Scale Multi-View and Visual-Text Anomaly Detection Dataset for Tiny Objects.
\newblock In \emph{CVPR}, 25518--25527.

\bibitem[{Grattafiori et~al.(2024)Grattafiori, Dubey, Jauhri, Pandey, Kadian et~al.}]{grattafiori2024llama3}
Grattafiori, A.; Dubey, A.; Jauhri, A.; Pandey, A.; Kadian, A.; et~al. 2024.
\newblock The {Llama} 3 Herd of Models.
\newblock arXiv:2407.21783.

\bibitem[{Gu et~al.(2024)Gu, Zhu, Zhu, Chen, Tang, and Wang}]{gu2024anomalygpt}
Gu, Z.; Zhu, B.; Zhu, G.; Chen, Y.; Tang, M.; and Wang, J. 2024.
\newblock {AnomalyGPT}: Detecting Industrial Anomalies Using Large Vision-Language Models.
\newblock In \emph{AAAI}, 1932--1940.

\bibitem[{Guan et~al.(2025)Guan, Lan, Cao, Tan, Zhu, and Wang}]{guan2025emit}
Guan, W.; Lan, J.; Cao, J.; Tan, H.; Zhu, H.; and Wang, W. 2025.
\newblock {EMIT}: Enhancing {MLLMs} for Industrial Anomaly Detection via Difficulty-Aware {GRPO}.
\newblock arXiv:2507.21619.

\bibitem[{Gudovskiy, Ishizaka, and Kozuka(2022)}]{gudovskiy2022cflow}
Gudovskiy, D.; Ishizaka, S.; and Kozuka, K. 2022.
\newblock {CFLOW-AD}: Real-Time Unsupervised Anomaly Detection with Localization via Conditional Normalizing Flows.
\newblock In \emph{WACV}, 1819--1828.

\bibitem[{Jeong et~al.(2023)Jeong, Zou, Kim, Zhang, Ravichandran, and Dabeer}]{jeong2023winclip}
Jeong, J.; Zou, Y.; Kim, T.; Zhang, D.; Ravichandran, A.; and Dabeer, O. 2023.
\newblock {WinCLIP}: Zero-/Few-Shot Anomaly Classification and Segmentation.
\newblock In \emph{CVPR}, 19606--19616.

\bibitem[{Jiang et~al.(2026)Jiang, Guo, Li, Liu, Gao, Deng, Liu, Zhao, Wang, and Zheng}]{jiang2026adcopilot}
Jiang, X.; Guo, Y.; Li, J.; Liu, Y.; Gao, B.-B.; Deng, H.; Liu, J.; Zhao, H.; Wang, C.; and Zheng, F. 2026.
\newblock {AD-Copilot}: A Vision-Language Assistant for Industrial Anomaly Detection via Visual In-Context Comparison.
\newblock arXiv:2603.13779.

\bibitem[{Jiang et~al.(2025)Jiang, Li, Deng, Liu, Gao, Zhou, Li, Wang, and Zheng}]{jiang2025mmad}
Jiang, X.; Li, J.; Deng, H.; Liu, Y.; Gao, B.-B.; Zhou, Y.; Li, J.; Wang, C.; and Zheng, F. 2025.
\newblock {MMAD}: A Comprehensive Benchmark for Multimodal Large Language Models in Industrial Anomaly Detection.
\newblock In \emph{ICLR}.

\bibitem[{Kang et~al.(2026)Kang, Lee, Kim, and Park}]{kang2026judo}
Kang, H.; Lee, W.; Kim, J.; and Park, H. 2026.
\newblock {JUDO}: A Juxtaposed Domain-Oriented Multimodal Reasoner for Industrial Anomaly QA.
\newblock In \emph{ICLR}.

\bibitem[{Li et~al.(2023)Li, Li, Savarese, and Hoi}]{li2023blip2}
Li, J.; Li, D.; Savarese, S.; and Hoi, S. 2023.
\newblock {BLIP}-2: Bootstrapping Language-Image Pre-training with Frozen Image Encoders and Large Language Models.
\newblock In \emph{ICML}, 19730--19742.

\bibitem[{Li et~al.(2024{\natexlab{a}})Li, Huang, Xue, and Zhou}]{li2024musc}
Li, X.; Huang, Z.; Xue, F.; and Zhou, Y. 2024{\natexlab{a}}.
\newblock {MuSc}: Zero-Shot Industrial Anomaly Classification and Segmentation with Mutual Scoring of the Unlabeled Images.
\newblock In \emph{ICLR}.

\bibitem[{Li et~al.(2024{\natexlab{b}})Li, Zhang, Tan, Chen, Qu, Xie, and Ma}]{li2024promptad}
Li, X.; Zhang, Z.; Tan, X.; Chen, C.; Qu, Y.; Xie, Y.; and Ma, L. 2024{\natexlab{b}}.
\newblock {PromptAD}: Learning Prompts with Only Normal Samples for Few-Shot Anomaly Detection.
\newblock In \emph{CVPR}, 16838--16848.

\bibitem[{Li et~al.(2025)Li, Cao, Liu, Xiong, Dong, and Huang}]{li2025iadr1}
Li, Y.; Cao, Y.; Liu, C.; Xiong, Y.; Dong, X.; and Huang, C. 2025.
\newblock {IAD-R1}: Reinforcing Consistent Reasoning in Industrial Anomaly Detection.
\newblock arXiv:2508.09178.

\bibitem[{Liao et~al.(2025)Liao, Su, Tu, Jin, Sun, Li, Tao, Xu, and Yang}]{liao2025adfm}
Liao, J.; Su, Y.; Tu, R.-C.; Jin, Z.; Sun, W.; Li, Y.; Tao, D.; Xu, X.; and Yang, X. 2025.
\newblock {AD-FM}: Multimodal {LLMs} for Anomaly Detection via Multi-Stage Reasoning and Fine-Grained Reward Optimization.
\newblock arXiv:2508.04175.

\bibitem[{Liu et~al.(2024)Liu, Li, Li, and Lee}]{liu2024llavanext}
Liu, H.; Li, C.; Li, Y.; and Lee, Y.~J. 2024.
\newblock {LLaVA-NeXT}: Improved Reasoning, OCR, and World Knowledge.
\newblock \url{https://llava-vl.github.io/blog/2024-01-30-llava-next/}.
\newblock Accessed: 2026-12-10.

\bibitem[{Liu et~al.(2023)Liu, Li, Wu, and Lee}]{liu2023llava}
Liu, H.; Li, C.; Wu, Q.; and Lee, Y.~J. 2023.
\newblock Visual Instruction Tuning.
\newblock In \emph{NeurIPS}, 34892--34916.

\bibitem[{Lv, Fu, and Qi(2025)}]{lv2025robosgg}
Lv, C.; Fu, Z.; and Qi, M. 2025.
\newblock {Robo-SGG}: Exploiting Layout-Oriented Normalization and Restitution Can Improve Robust Scene Graph Generation.
\newblock arXiv:2504.12606.

\bibitem[{Lv et~al.(2024)Lv, Qi, Li, Yang, and Ma}]{lv2024sgformer}
Lv, C.; Qi, M.; Li, X.; Yang, Z.; and Ma, H. 2024.
\newblock {SGFormer}: Semantic Graph Transformer for Point Cloud-Based {3D} Scene Graph Generation.
\newblock In \emph{AAAI}, volume~38, 4035--4043.

\bibitem[{Ma et~al.(2025)Ma, Zhang, Yao, Tang, Wu, Li, Yan, Jiang, and Zhou}]{ma2025aaclip}
Ma, W.; Zhang, X.; Yao, Q.; Tang, F.; Wu, C.; Li, Y.; Yan, R.; Jiang, Z.; and Zhou, S.~K. 2025.
\newblock {AA-CLIP}: Enhancing Zero-Shot Anomaly Detection via Anomaly-Aware {CLIP}.
\newblock In \emph{CVPR}, 4744--4754.

\bibitem[{Ni, Chen, and Yang(2026)}]{ni2026imdd1m}
Ni, T.; Chen, Z.; and Yang, Y. 2026.
\newblock {IMDD-1M}: Towards Open-Vocabulary Industrial Defect Understanding with a Large-Scale Multimodal Dataset.
\newblock In \emph{CVPR}.

\bibitem[{Qi et~al.(2026{\natexlab{a}})Qi, Ji, Yun, Zhang, and Ma}]{qi2026chainofevidence}
Qi, M.; Ji, H.; Yun, W.; Zhang, X.; and Ma, H. 2026{\natexlab{a}}.
\newblock Chain-of-Evidence Multimodal Reasoning for Few-shot Temporal Action Localization.
\newblock \emph{IEEE TIP}, 35: 9028--9041.

\bibitem[{Qi, Lv, and Ma(2026)}]{qi2026counterfactual}
Qi, M.; Lv, C.; and Ma, H. 2026.
\newblock Robust Disentangled Counterfactual Learning for Physical Audiovisual Commonsense Reasoning.
\newblock \emph{IEEE TPAMI}, 48(3): 2514--2527.

\bibitem[{Qi et~al.(2025)Qi, Peng, Zhang, Zhu, Li, and Ma}]{qi2025synergistic}
Qi, M.; Peng, J.; Zhang, J.; Zhu, J.; Li, Y.; and Ma, H. 2025.
\newblock Synergistic Tensor and Pipeline Parallelism.
\newblock In \emph{NeurIPS}.

\bibitem[{Qi et~al.(2026{\natexlab{b}})Qi, Peng, Zhang, and Ma}]{qi2026balancedpose}
Qi, M.; Peng, J.; Zhang, X.; and Ma, H. 2026{\natexlab{b}}.
\newblock Towards Balanced Multi-Modal Learning in {3D} Human Pose Estimation.
\newblock In \emph{CVPR}.

\bibitem[{Qi et~al.(2026{\natexlab{c}})Qi, Wu, Yun, Zhang, and Ma}]{qi2026actionform}
Qi, M.; Wu, Y.; Yun, W.; Zhang, X.; and Ma, H. 2026{\natexlab{c}}.
\newblock Explainable Action Form Assessment by Exploiting Multimodal Chain-of-Thoughts Reasoning.
\newblock \emph{IEEE TIP}, 35: 6371--6384.

\bibitem[{Qi, Yang, and Ma(2026)}]{qi2026trajectory}
Qi, M.; Yang, Y.; and Ma, H. 2026.
\newblock Learning Group Interactions and Semantic Intentions for Multi-Object Trajectory Prediction.
\newblock \emph{IEEE TPAMI}, 1--15.

\bibitem[{Qi et~al.(2026{\natexlab{d}})Qi, Zhu, Li, Bi, Qi, Ma, and Yang}]{qi2026dcsam}
Qi, M.; Zhu, P.; Li, X.; Bi, X.; Qi, L.; Ma, H.; and Yang, M.-H. 2026{\natexlab{d}}.
\newblock {DC-SAM}: In-Context Segment Anything in Images and Videos via Dual Consistency.
\newblock \emph{IEEE TPAMI}, 48(4): 4642--4656.

\bibitem[{Qin et~al.(2023)Qin, Gu, Yu, and Zhang}]{qin2023pdreal}
Qin, J.; Gu, C.; Yu, J.; and Zhang, C. 2023.
\newblock Image-Pointcloud Fusion Based Anomaly Detection Using {PD-REAL} Dataset.
\newblock arXiv:2311.04095.

\bibitem[{Qu et~al.(2024)Qu, Tao, Prasad, Shen, Zhang, Gong, and Ding}]{qu2024vcpclip}
Qu, Z.; Tao, X.; Prasad, M.; Shen, F.; Zhang, Z.; Gong, X.; and Ding, G. 2024.
\newblock {VCP-CLIP}: A Visual Context Prompting Model for Zero-Shot Anomaly Segmentation.
\newblock In \emph{ECCV}, 301--317.

\bibitem[{{Qwen Team}(2025{\natexlab{a}})}]{qwen2025qwen25vl}
{Qwen Team}. 2025{\natexlab{a}}.
\newblock {Qwen2.5-VL} Technical Report.
\newblock arXiv:2502.13923.

\bibitem[{{Qwen Team}(2025{\natexlab{b}})}]{qwen2025qwen3vl}
{Qwen Team}. 2025{\natexlab{b}}.
\newblock {Qwen3-VL} Technical Report.
\newblock arXiv:2511.21631.

\bibitem[{Radford et~al.(2021)Radford, Kim, Hallacy, Ramesh, Goh, Agarwal, Sastry, Askell, Mishkin, Clark, Krueger, and Sutskever}]{radford2021clip}
Radford, A.; Kim, J.~W.; Hallacy, C.; Ramesh, A.; Goh, G.; Agarwal, S.; Sastry, G.; Askell, A.; Mishkin, P.; Clark, J.; Krueger, G.; and Sutskever, I. 2021.
\newblock Learning Transferable Visual Models From Natural Language Supervision.
\newblock In \emph{ICML}, 8748--8763.

\bibitem[{Roth et~al.(2022)Roth, Pemula, Zepeda, Scholkopf, Brox, and Gehler}]{roth2022patchcore}
Roth, K.; Pemula, L.; Zepeda, J.; Scholkopf, B.; Brox, T.; and Gehler, P. 2022.
\newblock Towards Total Recall in Industrial Anomaly Detection.
\newblock In \emph{CVPR}, 14318--14328.

\bibitem[{Schlagenhauf and Landwehr(2021)}]{schlagenhauf2021bsdata}
Schlagenhauf, T.; and Landwehr, M. 2021.
\newblock Industrial Machine Tool Component Surface Defect Dataset.
\newblock \emph{Data in Brief}, 39: 107643.

\bibitem[{Wang et~al.(2024)Wang, Zhu, Gao, Gan, Zhang, Gu, Qian, Chen, and Ma}]{wang2024realiad}
Wang, C.; Zhu, W.; Gao, B.-B.; Gan, Z.; Zhang, J.; Gu, Z.; Qian, S.; Chen, M.; and Ma, L. 2024.
\newblock {Real-IAD}: A Real-World Multi-View Dataset for Benchmarking Versatile Industrial Anomaly Detection.
\newblock In \emph{CVPR}, 22883--22892.

\bibitem[{Wang et~al.(2021)Wang, Han, Ding, and Huang}]{wang2021stfpm}
Wang, G.; Han, S.; Ding, E.; and Huang, D. 2021.
\newblock Student-Teacher Feature Pyramid Matching for Anomaly Detection.
\newblock In \emph{BMVC}.

\bibitem[{Wang et~al.(2026{\natexlab{a}})Wang, Wu, Zhang, and Qi}]{wang2026vto}
Wang, R.; Wu, Y.; Zhang, X.; and Qi, M. 2026{\natexlab{a}}.
\newblock {VTO}: Visual Tool Orchestration for Video Anomaly Detection.
\newblock In \emph{ACM MM}, 10469--10478.

\bibitem[{Wang et~al.(2025)Wang, Zhu, Chen et~al.}]{wang2025internvl35}
Wang, W.; Zhu, J.; Chen, Z.; et~al. 2025.
\newblock {InternVL3.5}: Advancing Open-Source Multimodal Models in Versatility, Reasoning, and Efficiency.
\newblock arXiv:2510.01834.

\bibitem[{Wang et~al.(2026{\natexlab{b}})Wang, Fan, Tan, Zhong, Yuan, Li, Jiang, Zhang, Shao, Wang, and Xiao}]{wang2026maugpt}
Wang, Z.; Fan, Z.; Tan, S.; Zhong, Y.; Yuan, Y.; Li, H.; Jiang, H.; Zhang, W.; Shao, F.; Wang, H.; and Xiao, J. 2026{\natexlab{b}}.
\newblock {MAU-GPT}: Enhancing Multi-Type Industrial Anomaly Understanding via Anomaly-Aware and Generalist Experts Adaptation.
\newblock arXiv:2602.07011.

\bibitem[{Xu et~al.(2025)Xu, Lo, Safaei, Patel, and Dwivedi}]{xu2025zeroshot}
Xu, J.; Lo, S.-Y.; Safaei, B.; Patel, V.~M.; and Dwivedi, I. 2025.
\newblock Towards Zero-Shot Anomaly Detection and Reasoning with Multimodal Large Language Models.
\newblock In \emph{CVPR}.

\bibitem[{Yang et~al.(2025)Yang, Xing, Sun, Guo, Ma, Li, and Zeng}]{yang2025threedcad}
Yang, E.; Xing, P.; Sun, H.; Guo, W.; Ma, Y.; Li, Z.; and Zeng, D. 2025.
\newblock {3CAD}: A Large-Scale Real-World {3C} Product Dataset for Unsupervised Anomaly Detection.
\newblock In \emph{AAAI}, volume~39, 9175--9183.

\bibitem[{Yao et~al.(2026)Yao, Qian, Shi, Song, and Zhang}]{yao2026mmrad}
Yao, X.; Qian, Z.; Shi, C.; Song, J.; and Zhang, C. 2026.
\newblock {MMR-AD}: A Large-Scale Multimodal Dataset for Benchmarking General Anomaly Detection with Multimodal Large Language Models.
\newblock In \emph{CVPR}, 43072--43082.

\bibitem[{You et~al.(2022)You, Cui, Shen, Yang, Lu, Zheng, and Le}]{you2022unified}
You, Z.; Cui, L.; Shen, Y.; Yang, K.; Lu, X.; Zheng, Y.; and Le, X. 2022.
\newblock A Unified Model for Multi-Class Anomaly Detection.
\newblock In \emph{NeurIPS}, 4571--4584.

\bibitem[{Zavrtanik, Kristan, and Sko{\v{c}}aj(2021)}]{zavrtanik2021draem}
Zavrtanik, V.; Kristan, M.; and Sko{\v{c}}aj, D. 2021.
\newblock {DRAEM}: A Discriminatively Trained Reconstruction Embedding for Surface Anomaly Detection.
\newblock In \emph{ICCV}, 8330--8339.

\bibitem[{Zhang et~al.(2025)Zhang, Ruan, Gao, Liu, and Fu}]{zhang2025eiad}
Zhang, Z.; Ruan, J.; Gao, X.; Liu, T.; and Fu, Y. 2025.
\newblock {EIAD}: Explainable Industrial Anomaly Detection via Multi-Modal Large Language Models.
\newblock In \emph{ICME}, 1--6.

\bibitem[{Zhao et~al.(2025)Zhao, Lin, Han, Zhao, and Wei}]{zhao2025omniad}
Zhao, S.; Lin, Y.; Han, L.; Zhao, Y.; and Wei, Y. 2025.
\newblock {OmniAD}: Detect and Understand Industrial Anomaly via Multimodal Reasoning.
\newblock arXiv:2505.22039.

\bibitem[{Zhou et~al.(2024)Zhou, Pang, Tian, He, and Chen}]{zhou2024anomalyclip}
Zhou, Q.; Pang, G.; Tian, Y.; He, S.; and Chen, J. 2024.
\newblock {AnomalyCLIP}: Object-Agnostic Prompt Learning for Zero-Shot Anomaly Detection.
\newblock In \emph{ICLR}.

\bibitem[{Zhu et~al.(2025)Zhu, Wang, Chen et~al.}]{zhu2025internvl3}
Zhu, J.; Wang, W.; Chen, Z.; et~al. 2025.
\newblock {InternVL3}: Exploring Advanced Training and Test-Time Recipes for Open-Source Multimodal Models.
\newblock arXiv:2504.10479.

\bibitem[{Zou et~al.(2022)Zou, Jeong, Pemula, Zhang, and Dabeer}]{zou2022visa}
Zou, Y.; Jeong, J.; Pemula, L.; Zhang, D.; and Dabeer, O. 2022.
\newblock {SPot-the-Difference} Self-Supervised Pre-Training for Anomaly Detection and Segmentation.
\newblock In \emph{ECCV}.

\end{thebibliography}

    \end{document}